\documentclass[lettersize,journal]{IEEEtran}
\usepackage[T1]{fontenc}
\usepackage{newunicodechar}
\newunicodechar{–}{\textendash}
\newunicodechar{’}{\textquoteright}
\usepackage{amsmath,amssymb,amsfonts}
\usepackage{graphicx}
\usepackage{xcolor}
\usepackage{url}
\usepackage{cite}
\usepackage{stfloats}
\usepackage[hidelinks]{hyperref}
\providecommand{\Description}[1]{}
\usepackage{booktabs}
\usepackage{multirow}
\usepackage{tabularx}
\usepackage{placeins}

\begin{document}
\title{Adaptive Correction Learning for Time Series Forecasting with Future Exogenous Variables}
\author{Xinhao~Wu\raisebox{.55ex}{\scalebox{.65}{\normalsize\(\dagger\)}}, Yutai~Duan\raisebox{.55ex}{\scalebox{.65}{\normalsize\(\dagger\)}}, Jie~Liu\raisebox{.55ex}{\scalebox{.65}{\normalsize\(\ast\)}}, Xiangyu~Geng, Fu~Yan,
        Yu~Zhou, Hongliang~Yuan, Yimin~Dai, and~Ding~Hao%
\thanks{\raisebox{.55ex}{\scalebox{.65}{\normalsize\(\dagger\)}}~Xinhao Wu and Yutai Duan contributed equally to this work and share first authorship.}%
\thanks{This work has been submitted to the IEEE for possible publication. Copyright may be transferred without notice, after which this version may no longer be accessible.}%
\thanks{\raisebox{.55ex}{\scalebox{.65}{\normalsize\(\ast\)}}~Corresponding author: Jie Liu (e-mail: \href{mailto:jliu@nankai.edu.cn}{jliu@nankai.edu.cn}).}%
\thanks{Xinhao Wu, Jie Liu, Xiangyu Geng, Fu Yan, and Yu Zhou are with Nankai University.}%
\thanks{Yutai Duan is with the Data Department, China Unicom Software Research Institute.}%
\thanks{Hongliang Yuan, Yimin Dai, and Ding Hao are with AlphaESS.}}
\maketitle

\begin{abstract}

Many real-world time series forecasting tasks rely on future exogenous variables, which are typically obtained from external forecasting systems and jointly affect the endogenous series over the forecast horizon.
Although some existing methods incorporate future exogenous sequences as model inputs, their effects on the endogenous series are not always explicitly modeled.
To address this limitation, we propose CorrNet, a novel forecasting method that learns output-level corrections from exogenous series and applies them to endogenous predictions produced by existing forecasting models. This correction-based approach adaptively captures perturbations induced by exogenous signal variations while decoupling them from the intrinsic temporal dependencies of the endogenous series.
Specifically, CorrNet first introduces a Gated Corrective Network that selectively activates exogenous signals at each time step and regulates their corrective contributions to endogenous forecasts. The Attentional Variate Aggregator further learns variate-wise attention weights to capture the importance of different exogenous variables. Furthermore, CorrNet employs a Correction-based Loss to guide the learning of corrective terms, thereby promoting accurate corrections across the forecasting horizon. CorrNet is a plug-and-play correction framework that can be readily integrated into existing forecasting models. Extensive experiments across three categories of tasks involving 11 datasets demonstrate that CorrNet achieves state-of-the-art performance and strong generalizability.
\end{abstract}


\section{Introduction}

Time Series Forecasting (TSF) plays a critical role in a wide range of real-world applications, including energy systems~\cite{energy_1,energy_2,enery_3}, traffic flow prediction~\cite{traffic_1,traffic_2,traffic_3}, and financial markets~\cite{financial_1,financial_2}. Existing studies generally consider two forecasting paradigms: univariate forecasting based on a single time series~\cite{autoformer,PatchTST,Dlinear}, and multivariate forecasting~\cite{itransformer,simplebaseline_multivariate,duet_multivariate} with explicit modeling of dynamic variable dependencies to predict multiple time series.
Another important setting is time series forecasting with exogenous variables~\cite{timexer,crosslinear,TiDE,chronosx_exo}. We focus on the many-to-one setting, in which a model uses multiple external time series (exogenous variables) as auxiliary inputs to forecast a single target series (the endogenous variable). Historical observations describe the current state of the target series, while external conditions over the forecast horizon help shape its future trajectory. Future exogenous sequences provide advance information about these conditions and can therefore improve forecasts of the target series.
For example, photovoltaic power generation depends on solar irradiance, cloud cover, and other weather conditions during the forecast period. Similarly, electricity prices fluctuate with the balance between electricity supply and demand over that period. In practice, industrial forecasting services provide weather and electricity demand forecasts in advance, allowing models to use these estimates as future exogenous inputs.

\begin{figure*}[t]
  \centering
  \includegraphics[width=\linewidth]{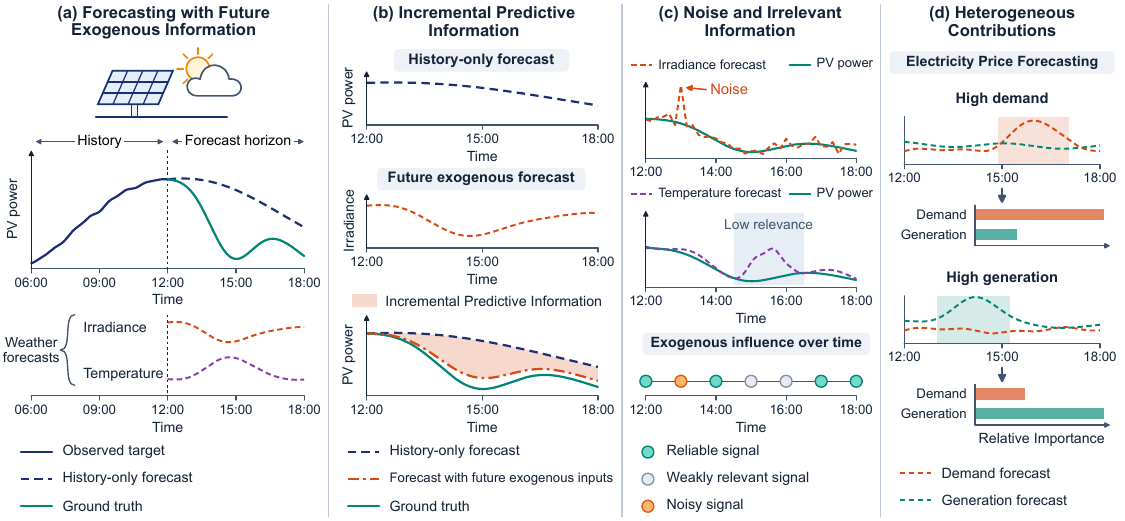}
  \caption{Illustration of time series forecasting with future exogenous variables and its associated challenges. (a) Future weather forecasts complement historical photovoltaic (PV) power observations. (b) Future irradiance forecasts provide incremental predictive information beyond historical observations. (c) Future exogenous variables may contain noise or irrelevant information at different forecast steps. (d) The relative contributions of demand and generation forecasts to electricity price forecasting vary across market conditions. }
  \label{fig:corrnet_motivation}
\end{figure*}

However, existing many-to-one forecasting methods still face three key challenges in effectively incorporating future exogenous information into their predictions, as illustrated in Fig.~\ref{fig:corrnet_motivation}(b)--(d).
A central challenge lies in identifying the incremental predictive information provided by future exogenous variables beyond the target's history.
Historical endogenous observations capture intrinsic temporal patterns of the target series, such as trends and periodicity, and provide a basis for forecasting.
However, changes in external conditions over the forecast horizon may cause the target to deviate from the trajectory implied by these historical patterns.
Although existing methods have incorporated future exogenous variables into forecasting models~\cite{timexer,chronos2},
the information they provide may partly overlap with that already captured by historical endogenous observations.
Thus, a key challenge is to identify the incremental predictive information provided by future exogenous variables, distinguish it from patterns already captured by endogenous history, and characterize how its contribution varies across forecast steps.
Another challenge arises from the noise and irrelevant information in future exogenous sequences.
Future exogenous sequences are often obtained from forecasting systems and are therefore subject to forecast errors, which may introduce random noise and systematic biases.
Moreover, the relevance of an exogenous variable to the target may vary across forecast steps.
In many-to-one forecasting, existing methods often combine endogenous and exogenous features without explicitly filtering out noisy or irrelevant signals at each step.
Such information may interfere with useful predictive signals and ultimately degrade forecasting performance.
Furthermore, future exogenous variables exhibit heterogeneous predictive contributions to the target series, and their relative importance may vary across forecasting contexts.
A uniform variable-fusion strategy may fail to highlight the exogenous variables that are most informative for a given prediction, while allowing weakly relevant or redundant variables to dilute useful predictive signals.
Therefore, a key challenge is to adaptively quantify the relative contribution of different future exogenous variables under changing forecasting contexts.

To address these challenges, we propose \textbf{CorrNet}, a corrective network that incorporates future exogenous information through forecast correction.
Specifically, CorrNet first generates a base forecast solely from historical endogenous observations and then learns correction signals from future exogenous sequences to refine the base forecast at each forecast step.
By separately learning the temporal patterns of the endogenous series and the corrections driven by future exogenous variables, CorrNet provides an explicit mechanism for capturing the incremental predictive information provided by future exogenous variables.
To mitigate interference from noise and irrelevant information in future exogenous sequences, we introduce a Gated Corrective Network, which adaptively regulates the magnitude of correction signals at each forecast step.
Furthermore, to account for the heterogeneous predictive contributions of different exogenous variables, we design an Attentional Variate Aggregator that adaptively weights and aggregates their correction signals according to their relative importance.
Finally, we introduce a Correction-based Loss (CorrLoss) that explicitly supervises correction learning using the target correction, guiding the model to learn accurate corrections across the forecast horizon. The target correction is defined as the residual between the ground truth and the base forecast.

Our main contributions are summarized as follows:
\begin{itemize}
    \item[\textendash] We propose \textbf{CorrNet}, a correction-based
    framework for time series forecasting with future exogenous
    variables. This framework
    provides an explicit mechanism for capturing the incremental
    predictive information of future exogenous variables beyond
    the temporal patterns learned from historical endogenous observations.

    \item[\textendash] We introduce three complementary components
    to facilitate correction learning.
    (i)~The \textbf{Gated Corrective Network} adaptively regulates
    correction signals at each forecast step to suppress noise
    and irrelevant information.
    (ii)~The \textbf{Attentional Variate Aggregator} accounts for
    the heterogeneous predictive contributions of exogenous
    variables by adaptively weighting and aggregating their
    correction signals.
    (iii)~The \textbf{Correction-based Loss} explicitly supervises
    correction learning using the target correction, guiding the
    model to learn accurate corrections across the forecast horizon.

    \item[\textendash] Extensive experiments demonstrate that CorrNet enables seamless integration with mainstream time series forecasting models in a plug-and-play manner, and achieves state-of-the-art performance with strong generalizability on three categories of tasks involving 11 datasets.
\end{itemize}

\section{Related Work}

\subsection{Time Series Forecasting}

Time series forecasting methods can be broadly categorized into channel-independent (CI) and channel-dependent (CD) paradigms.
CI methods model each variate independently, achieving strong univariate performance and high computational efficiency in multivariate settings. Representative approaches include linear models such as RLinear~\cite{Rlinear} and DLinear~\cite{Dlinear}, as well as PatchTST~\cite{PatchTST}, which employs patching with a Transformer backbone to capture long-range temporal dependencies.
In contrast, CD methods learn inter-variable dependencies. Crossformer~\cite{crossformer} adopts a two-stage attention mechanism with segment-wise tokenization, iTransformer~\cite{itransformer} treats variables as tokens to enable variate-wise attention, and Triformer~\cite{Triformer} leverages triangular attention to characterize correlation structures among variables. Beyond inter-variable dependency modeling, SegRNN~\cite{SegRNN} and TimesNet~\cite{TimesNet} enhance temporal representations through segmentation-based recurrent modeling and period-aware convolution, respectively.
In addition, plug-and-play techniques have been proposed to improve existing TSF models. RevIN~\cite{RevIN} addresses distribution shift via reversible instance normalization, FAN~\cite{FAN} introduces frequency normalization for non-stationary series, and DBLoss~\cite{DBLoss} incorporates decomposition-based supervision for trend and seasonal components. Implicit decoding~\cite{implicit_decode} further refines the decoding process using frequency-domain features.

\subsection{Forecasting with Exogenous Variables}

Forecasting with exogenous variables has long been studied in both statistical and deep learning paradigms. Traditional statistical models such as ARIMAX~\cite{ARIMAX} and SARIMAX~\cite{SARIMAX} extend autoregressive forecasting by incorporating external regressors, yet they often struggle to capture complex nonlinear dependencies. In deep learning, TiDE~\cite{TiDE} proposes an MLP-based architecture that explicitly incorporates exogenous covariates for long-term time series forecasting.
TimeXer~\cite{timexer} employs self-attention and cross-attention mechanisms to model inter-variable dependencies, while CrossLinear~\cite{crosslinear} adopts 1D convolution to capture cross-correlations, serving as a plug-and-play embedding module. Despite these advances, existing approaches mainly rely on feature fusion or joint encoding of endogenous and exogenous sequences. In many-to-one forecasting scenarios, future exogenous variables may provide incremental predictive information beyond historical endogenous observations. However, existing feature fusion strategies make it difficult to explicitly identify such information and distinguish it from noise introduced by exogenous forecasts.

\begin{figure}[!t]
  \centering
  \includegraphics[width=\linewidth]{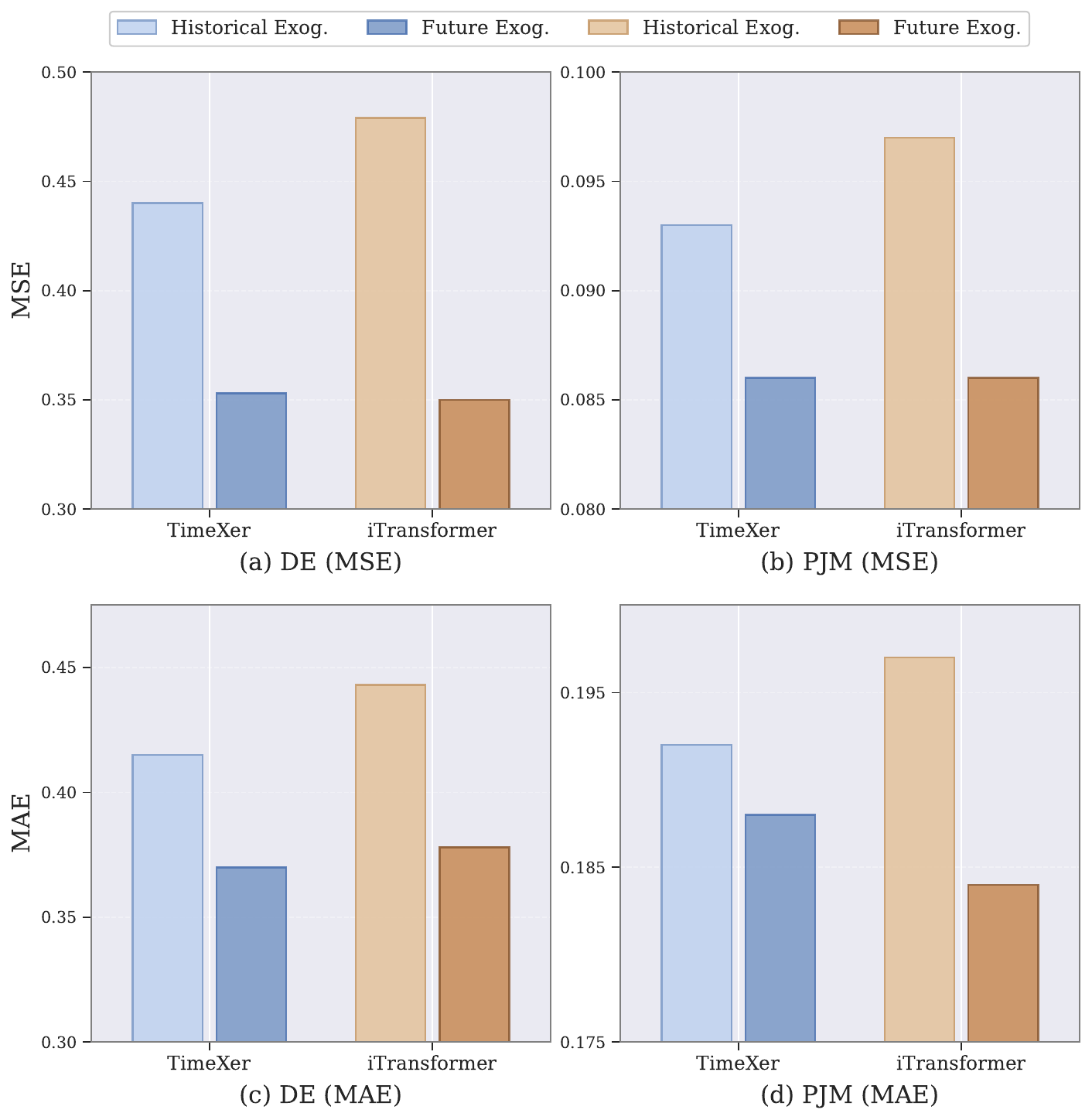}
  \caption{Performance on the DE and PJM datasets from the Electricity Price Forecasting (EPF) benchmark \cite{EPF} with historical exogenous variables and future-predicted exogenous variables. For both TimeXer and iTransformer, incorporating future exogenous information consistently improves forecasting performance over using historical exogenous sequences across both MSE and MAE metrics.}
  \label{future_vs_old}
\end{figure}

\section{An Experimental Investigation}

In this section, we investigate the impact of future exogenous sequences on endogenous prediction in many-to-one forecasting scenarios. Assuming that future exogenous variables are available in advance through industrial forecasting systems, we conduct experiments on DE and PJM datasets from the Electricity Price Forecasting benchmark (EPF)~\cite{EPF}, which represent the European and North American electricity markets. Both datasets are sampled at an hourly resolution, and the forecasting task is to predict electricity prices over the next 24 hours.
We then design comparative experiments to evaluate the impact of future versus historical exogenous inputs. For exogenous variables, we consider two comparative settings: \textbf{(i)} a setting that uses historical exogenous observations, and \textbf{(ii)} a setting with future exogenous sequences.
We evaluate two representative time series forecasting models, TimeXer and iTransformer, using MSE and MAE as evaluation metrics.

As shown in Figure~\ref{future_vs_old}, incorporating future exogenous sequences consistently leads to superior forecasting performance across both datasets and models, compared to relying only on historical exogenous information. This observation indicates that future exogenous sequences provide more direct and effective prior information for endogenous prediction, thereby substantially improving forecasting accuracy. Although such future exogenous variables are typically generated by industrial forecasting systems and inevitably contain noise and systematic biases, their negative effects are outweighed by the informative priors they convey.
However, the predictive information provided by future exogenous variables may partly overlap with that already captured by historical endogenous observations, while exogenous forecasts inevitably contain noise and systematic biases.
Effectively identifying incremental predictive information and extracting reliable signals from future exogenous variables remains an open challenge and constitutes the central focus of this work.

\begin{figure*}[t]
  \centering
  \includegraphics[width=\textwidth]{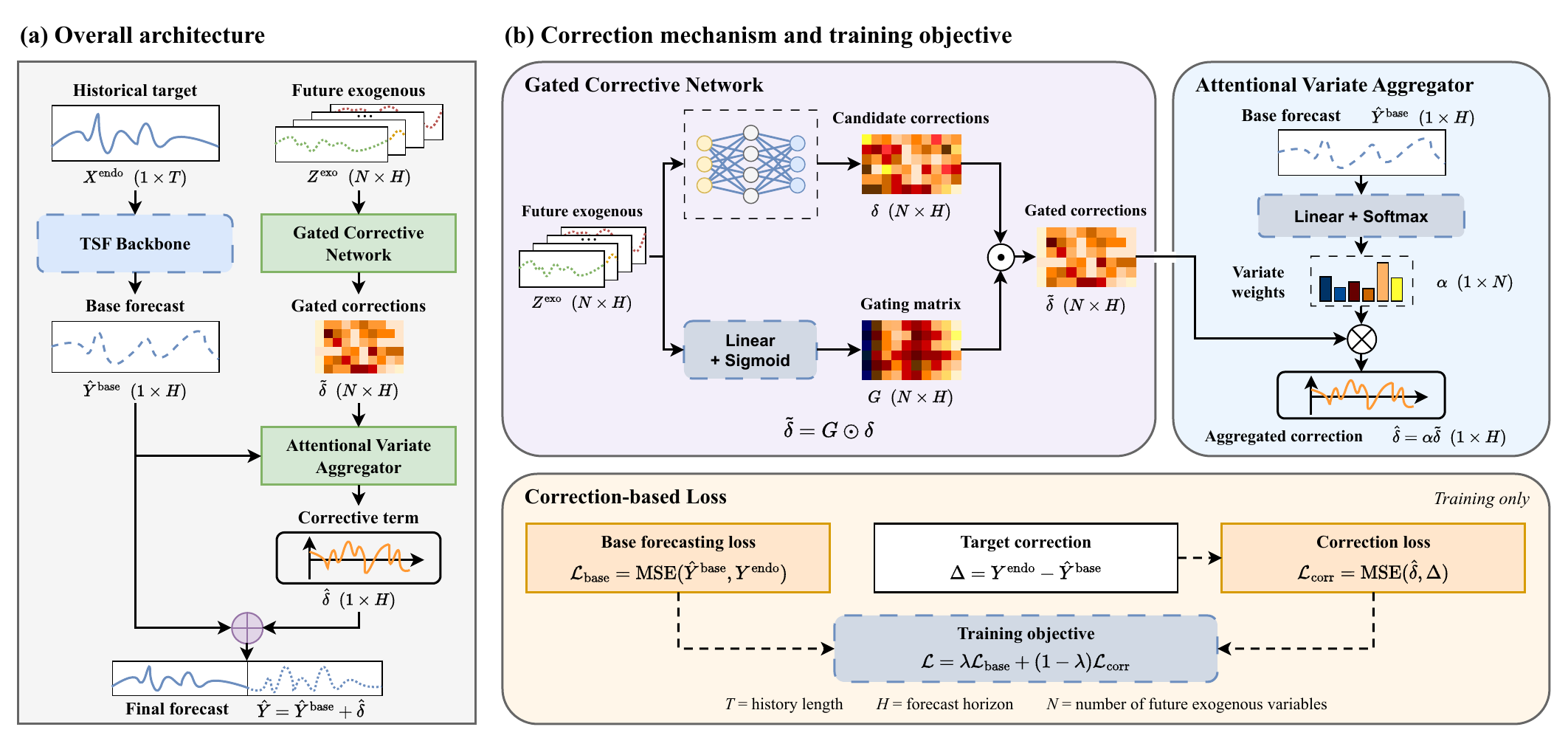}
  \caption{Architecture of CorrNet. The input endogenous time series are first transformed into base forecasts by off-the-shelf time series forecasting models. CorrNet then learns corrective terms from future exogenous time series to refine these base predictions. A gating mechanism adaptively filters future exogenous information, while an Attentional Variate Aggregator learns the influence of exogenous variables, together with a Correction-based Loss that explicitly facilitates the learning of corrective terms.}
  \label{fig:main}
\end{figure*}

\section{Methodology}

\subsection{Problem Definition}

Given the historical observations of the endogenous variable
$\mathbf{X}_{1:T,1}^{endo} = \{x_1, x_2, \dots, x_T\} \in \mathbb{R}^{1 \times T}$,
where $T$ denotes the length of the lookback window, and multiple future exogenous time series
$\mathbf{Z}_{T+1:T+H,N}^{\mathrm{exo}} = \{\mathbf{z}_1, \mathbf{z}_2, \dots, \mathbf{z}_N\}
\in \mathbb{R}^{N \times H}$,
where $N$ denotes the number of exogenous variables,
which are assumed to be known or reliably predicted in advance for future time steps, the goal is to predict the future endogenous sequence over a forecasting horizon $H$,
denoted as
$\mathbf{X}_{T+1:T+H,1}^{\mathrm{endo}} = \{x_{T+1}, \dots, x_{T+H}\} \in \mathbb{R}^{1 \times H}$.

The forecasting task is thus formulated as learning a forecaster $\mathcal{F}$
that predicts the values of the endogenous variable over the next $H$ forecast steps:
\begin{equation}
    \hat{\mathbf{Y}}_{T+1:T+H,1}^{\mathrm{endo}}
    = \mathcal{F}\big(
    \mathbf{X}_{1:T,1}^{\mathrm{endo}},
    \mathbf{Z}_{T+1:T+H,N}^{\mathrm{exo}}
    \big).
\end{equation}

\subsection{Framework Overview}

In this section, we introduce the overall architecture of CorrNet, which leverages future exogenous information to correct univariate endogenous predictions (base forecast). We assume that future values of exogenous variables are forecasted or known in advance.

As illustrated in Figure~\ref{fig:main}, CorrNet consists of three key components: (1) \textbf{Gated Corrective Network}: a network that integrates a gating mechanism to extract informative signals from future exogenous sequences for correcting the base forecast, (2) \textbf{Attentional Variate Aggregator}: an aggregator that adaptively composes corrective signals induced by different exogenous variables, characterizing the influence of each exogenous variable, (3) \textbf{Correction-based Loss}: a loss function that decomposes the training objective into a historical forecasting loss and a future correction loss, where the former optimizes the univariate forecasts from the base model, and the latter guides the learning of correction terms based on future exogenous information.

\subsection{Gated Corrective Network}

Existing forecasting methods typically integrate endogenous and exogenous sequences through feature fusion, making it difficult to explicitly distinguish the predictive information already captured by historical endogenous observations from the incremental information provided by future exogenous variables.
Moreover, future exogenous series are often generated by forecasting systems. Although they provide strong prior information, such predictions inevitably contain noise and systematic biases, making it challenging to extract stable and reliable signals.
To address these challenges, we propose a Gated Corrective Network as a key component of CorrNet.

CorrNet first applies a forecasting backbone $f_{\text{base}}(\cdot)$, which can be instantiated with existing time series forecasting models~\cite{itransformer,PatchTST,timexer}.
The backbone receives the historical endogenous sequence as input and produces a base forecast for the next $H$ steps:
\begin{equation}
\hat{\mathbf{Y}}^{\mathrm{base}}_{T+1:T+H,1} = f(\mathbf{x}_{1:T,1}^{\mathrm{endo}}),
\qquad
\hat{\mathbf{Y}}^{\mathrm{base}}_{T+1:T+H,1} \in \mathbb{R}^{1\times H}.
\end{equation}
This design ensures that the model focuses on learning the intrinsic temporal dependencies of the historical endogenous series without interference from future exogenous variables.

Instead of directly fusing exogenous variables with the endogenous history,
we leverage them to estimate a correction signal that compensates for the discrepancy
between the base forecast and the ground truth.
Specifically, we introduce candidate correction signals over the forecast horizon
$\boldsymbol{\delta_{T+1:T+H,N}} = \{\boldsymbol{\delta}^{(1)}, \boldsymbol{\delta}^{(2)}, \dots, \boldsymbol{\delta}^{(N)}\}
\in \mathbb{R}^{N \times H}$,
where $\boldsymbol{\delta}^{(m)}$ captures the influence of the $m$-th future exogenous variable
over the forecasting horizon.
To generate these candidate corrections, we employ a shared MLP:
\begin{equation}
\boldsymbol{\delta_{T+1:T+H,N}} = \mathrm{Tanh}\!\left(\mathrm{MLP}
\big(\mathbf{Z}_{T+1:T+H,N}^{\mathrm{exo}}\big)\right),
\end{equation}
where $\mathrm{MLP}(\cdot)$ consists of multiple linear layers interleaved with GELU
activation functions.

As discussed above, future exogenous sequences inevitably contain noise and
systematic biases, which may lead to unreliable corrective signals.
To mitigate these issues, we introduce a gating mechanism that adaptively
modulates the magnitude of the correction at each forecast step.
For each exogenous variable $m$, we compute a timestep-wise gate
$\mathbf{g}^{(m)} \in (0,1)^H$ based on its future exogenous sequence:
\begin{equation}
\mathbf{g}^{(m)} = \sigma \!\left( W_g \mathbf{z}^{(m)} + b_g \right),
\end{equation}
where $\mathbf{z}^{(m)} \in \mathbb{R}^H$ denotes the $m$-th future exogenous sequence,
$\sigma(\cdot)$ is the sigmoid activation function, and $W_g$ and $b_g$ are learnable
parameters.
The gating matrix $\mathbf{G}_{T+1:T+H,N} \in (0,1)^{N \times H}$ is defined by
stacking the gate vectors of all exogenous variables.
The gated correction signals are then obtained via element-wise modulation:
\begin{equation}
\tilde{\boldsymbol{\delta}}_{T+1:T+H,N}
= \mathbf{G}_{T+1:T+H,N} \odot \boldsymbol{\delta}_{T+1:T+H,N},
\end{equation}
where $\boldsymbol{\delta}_{T+1:T+H,N} \in \mathbb{R}^{N \times H}$ denotes the candidate
correction signals generated by the shared MLP.
The Gated Corrective Network dynamically filters noisy or unreliable exogenous information while preserving informative components, allowing the model to adapt to diverse dependency patterns between exogenous and endogenous variables.

\begin{table*}[!t]
\centering
\caption{Statistics of datasets.}
\label{tab:dataset_summary}
\begingroup
\small
\setlength{\tabcolsep}{3pt}
\renewcommand{\arraystretch}{1.12}
\setlength{\aboverulesep}{0.35ex}
\setlength{\belowrulesep}{0.35ex}
\begin{tabularx}{\textwidth}{@{}>{\centering\arraybackslash}p{0.09\textwidth}>{\centering\arraybackslash}p{0.13\textwidth}>{\raggedright\arraybackslash}X>{\raggedright\arraybackslash}X>{\centering\arraybackslash}p{0.09\textwidth}>{\centering\arraybackslash}p{0.19\textwidth}@{}}
\toprule
\textbf{Dataset} & \textbf{Domain} & \textbf{Ex. Descriptions} & \textbf{En. Descriptions} & \textbf{Frequency} & \textbf{Dataset Size} \\
\midrule
NP & Electricity & System load, wind generation & Electricity Price in Nordic countries & 1h & (36500, 5219, 10460) \\
\midrule[0.25pt]
PJM & Electricity & System load, COMED zonal demand & Electricity Price in Pennsylvania–New Jersey–Maryland & 1h & (36500, 5219, 10460) \\
\midrule[0.25pt]
BE & Electricity & Power generation, system load & Day-ahead electricity price in Belgium & 1h & (36500, 5219, 10460) \\
\midrule[0.25pt]
FR & Electricity & Power generation, system load & Day-ahead electricity price in France & 1h & (36500, 5219, 10460) \\
\midrule[0.25pt]
DE & Electricity & Wind generation, Amprion zonal load & Day-ahead electricity price in Germany & 1h & (36500, 5219, 10460) \\
\midrule[0.5pt]
Wittorf & Photovoltaic power & GHI, Elev Ang, Solar Rad, DHI, DNI (solar-related variables) & PV power generation in Wittorf, Germany & 15min & (9982, 1939, 8044) \\
\midrule[0.25pt]
Dortmund & Photovoltaic power & GHI, Elev Ang, Solar Rad, DHI, DNI & PV power generation in Dortmund, Germany & 15min & (9982, 1939, 8044) \\
\midrule[0.25pt]
Apen & Photovoltaic power & GHI, Elev Ang, Solar Rad, DHI, DNI & PV power generation in Apen, Germany & 15min & (9982, 1939, 8044) \\
\midrule[0.5pt]
Wittorf & Residential load & Temperature, relative humidity & Residential load in Wittorf, Germany & 15min & (9982, 1939, 8044) \\
\midrule[0.25pt]
Dortmund & Residential load & Temperature, relative humidity & Residential load in Dortmund, Germany & 15min & (9982, 1939, 8044) \\
\midrule[0.25pt]
Apen & Residential load & Temperature, relative humidity & Residential load in Apen, Germany & 15min & (9982, 1939, 8044) \\
\bottomrule
\end{tabularx}
\par\vspace{0.5ex}
\parbox{\textwidth}{\footnotesize\raggedright "Ex. Descriptions" means the descriptions of exogenous variables, "En. Descriptions" means the descriptions of endogenous variables.}
\endgroup
\end{table*}

\begin{table*}[t]
\centering
\caption{Full results of the forecasting task on the EPF dataset. The w/ Future-Exog. refers to models augmented with predicted future values of exogenous variables as inputs, whereas w/ CorrNet corresponds to our proposed correction framework built upon the respective baseline models.}
\label{tab:main_results_epf}
\setlength{\tabcolsep}{3pt}
\resizebox{\linewidth}{!}{%
\begin{tabular}{c|cc|cc|cc|cc|cc|cc|cc|c}
\toprule
\multirow[c]{2}{*}{\raisebox{-0.4ex}{Method}}
& \multicolumn{2}{c|}{BE}
& \multicolumn{2}{c|}{DE}
& \multicolumn{2}{c|}{FR}
& \multicolumn{2}{c|}{NP}
& \multicolumn{2}{c|}{PJM}
& \multicolumn{2}{c|}{AVG}
& \multicolumn{2}{c|}{Improvement (\%)}
& \multicolumn{1}{c}{Best Count} \\
\cmidrule(lr){2-3}
\cmidrule(lr){4-5}
\cmidrule(lr){6-7}
\cmidrule(lr){8-9}
\cmidrule(lr){10-11}
\cmidrule(lr){12-13}
\cmidrule(lr){14-15}
\cmidrule(lr){16-16}
& MSE & MAE
& MSE & MAE
& MSE & MAE
& MSE & MAE
& MSE & MAE
& MSE & MAE
& MSE & MAE
& Total \\
\midrule

DLinear (2023) & 0.463 & 0.313 & 0.520 & 0.463 & 0.429 & 0.260 & 0.309 & 0.321 & 0.108 & 0.215 & 0.366 & 0.314 & - & - & 0 \\
w/ CorrNet & \textbf{0.403} & \textbf{0.268} & \textbf{0.362} & \textbf{0.379} & \textbf{0.357} & \textbf{0.199} & \textbf{0.245} & \textbf{0.282} & \textbf{0.076} & \textbf{0.178} & \textbf{0.289} & \textbf{0.261} & \textbf{21.0\%} & \textbf{16.9\%} & \textbf{12} \\
\midrule

PatchTST (2023) & 0.400 & 0.262 & 0.461 & 0.432 & 0.411 & 0.220 & 0.267 & 0.284 & 0.106 & 0.209 & 0.330 & 0.282 & - & - & 0 \\
w/ CorrNet & \textbf{0.383} & \textbf{0.252} & \textbf{0.383} & \textbf{0.388} & \textbf{0.387} & \textbf{0.204} & \textbf{0.232} & \textbf{0.263} & \textbf{0.102} & \textbf{0.205} & \textbf{0.297} & \textbf{0.262} & \textbf{10.0\%} & \textbf{7.1\%} & \textbf{12} \\
\midrule

Crossformer (2023) & 0.420 & 0.290 & 0.574 & 0.430 & 0.434 & 0.208 & 0.240 & 0.285 & 0.101 & 0.199 & 0.354 & 0.284 & - & - & 0 \\
w/ Future-Exog. & 0.406 & 0.274 & 0.353 & \textbf{0.351} & 0.439 & 0.217 & \textbf{0.215} & \textbf{0.262} & 0.092 & 0.192 & 0.301 & 0.259 & 15.0\% & 8.8\% & 3 \\
w/ CorrNet & \textbf{0.377} & \textbf{0.250} & \textbf{0.341} & 0.368 & \textbf{0.410} & \textbf{0.200} & 0.237 & 0.270 & \textbf{0.073} & \textbf{0.174} & \textbf{0.288} & \textbf{0.252} & \textbf{18.6\%} & \textbf{11.3\%} & \textbf{9} \\
\midrule

iTransformer (2024) & 0.394 & 0.270 & 0.479 & 0.443 & 0.439 & 0.233 & 0.265 & 0.300 & 0.097 & 0.197 & 0.335 & 0.289 & - & - & 0 \\
w/ Future-Exog. & 0.396 & 0.264 & \textbf{0.350} & 0.378 & 0.431 & 0.223 & 0.242 & \textbf{0.267} & \textbf{0.086} & \textbf{0.184} & 0.301 & 0.263 & 10.1\% & 9.0\% & 4 \\
w/ CorrNet & \textbf{0.389} & \textbf{0.260} & 0.369 & \textbf{0.377} & \textbf{0.393} & \textbf{0.217} & \textbf{0.238} & 0.270 & \textbf{0.086} & \textbf{0.184} & \textbf{0.295} & \textbf{0.262} & \textbf{11.9\%} & \textbf{9.3\%} & \textbf{10} \\
\midrule

TimeXer (2024) & 0.379 & 0.243 & 0.440 & 0.415 & \textbf{0.385} & 0.208 & 0.236 & 0.268 & 0.093 & 0.192 & 0.307 & 0.265 & - & - & 1 \\
w/ Future-Exog. & 0.377 & \textbf{0.235} & 0.353 & \textbf{0.370} & 0.426 & 0.222 & 0.237 & 0.254 & 0.086 & 0.188 & 0.296 & 0.254 & 3.6\% & 4.2\% & 2 \\
w/ CorrNet & \textbf{0.374} & 0.241 & \textbf{0.351} & \textbf{0.370} & 0.386 & \textbf{0.196} & \textbf{0.214} & \textbf{0.251} & \textbf{0.083} & \textbf{0.187} & \textbf{0.282} & \textbf{0.249} & \textbf{8.1\%} & \textbf{6.0\%} & \textbf{10} \\
\midrule

CrossLinear (2025) & 0.372 & 0.248 & 0.437 & 0.413 & 0.384 & 0.207 & 0.232 & 0.268 & 0.092 & 0.193 & 0.303 & 0.266 & - & - & 0 \\
w/ Future-Exog. & 0.374 & 0.244 & \textbf{0.340} & \textbf{0.363} & 0.398 & 0.211 & 0.213 & \textbf{0.249} & 0.094 & 0.193 & 0.284 & 0.252 & 6.3\% & 5.3\% & 3 \\
w/ CorrNet & \textbf{0.371} & \textbf{0.243} & 0.369 & 0.372 & \textbf{0.375} & \textbf{0.197} & \textbf{0.212} & 0.250 & \textbf{0.085} & \textbf{0.185} & \textbf{0.282} & \textbf{0.249} & \textbf{6.9\%} & \textbf{6.4\%} & \textbf{9} \\

\bottomrule
\end{tabular}%
}
\end{table*}
\subsection{Attentional Variate Aggregator}

In the presence of multiple exogenous variables, their contributions to the endogenous variable can vary substantially. To characterize this heterogeneity, we introduce an Attentional Variate Aggregator \textbf{(AVA)} that assigns attention weights to the corrections induced by each exogenous variable, enabling the model to emphasize informative factors while down-weighting less relevant ones.
Given the base forecast $\hat{\mathbf{Y}}^{\mathrm{base}}_{T+1:T+H,1}$, we compute variable-level attention weights as:
\begin{equation}
\boldsymbol{\alpha} = \mathrm{Softmax} \!\left( W_r \hat{\mathbf{Y}}^{\mathrm{base}}_{T+1:T+H,1} + b_r \right),
\qquad
\boldsymbol{\alpha} \in \mathbb{R}^{1\times N},
\end{equation}
This mechanism enables the model to dynamically assess the importance of different exogenous variables, thereby emphasizing the corrective effects of key factors while mitigating the interference from redundant or weakly correlated variables. The gated correction signals are aggregated
across all exogenous variables as:
\begin{equation}
\boldsymbol{\hat{\delta}}_{T+1:T+H,1}
= \boldsymbol{\alpha}\,
\tilde{\boldsymbol{\delta}}_{T+1:T+H,N},
\qquad
\boldsymbol{\delta}_{T+1:T+H,1} \in \mathbb{R}^{1 \times H},
\label{eq:delta}
\end{equation}
where $\tilde{\boldsymbol{\delta}}_{T+1:T+H,N} \in \mathbb{R}^{N \times H}$
denotes the matrix of gated correction signals.
The final prediction is obtained by adding the aggregated correction signal
to the base forecast:
\begin{equation}
\hat{\mathbf{Y}}_{T+1:T+H,1}
= \hat{\mathbf{Y}}^{\mathrm{base}}_{T+1:T+H,1}
+ \hat{\boldsymbol{\delta}}_{T+1:T+H,1}.
\end{equation}

AVA assigns variable-level attention weights to the gated correction signals, allowing the model to selectively emphasize informative exogenous factors while suppressing the influence of redundant or weakly relevant variables.
This aggregation strategy improves the robustness of the correction process and enhances the model’s ability to leverage multivariate exogenous information in an interpretable manner.

\subsection{Loss Functions}

Inspired by prior studies on loss decomposition~\cite{DBLoss,FAN,hybrid_loss}, we introduce a correction-based loss function (\textbf{CorrLoss}), which decouples the training objective into two complementary components: an endogenous base forecasting loss and an exogenous correction loss.
\textbf{Endogenous Base Forecasting Loss}
constrains the model to approximate the performance upper bound of univariate forecasting using only endogenous historical observations, thereby ensuring a strong and stable base forecasting capability, as shown below:
\begin{equation}
\mathcal{L}_{base}
=
\mathrm{MSE}
\big(
\hat{\mathbf{Y}}^{\mathrm{base}}_{L+1:L+H,1},
\mathbf{Y}_{L+1:L+H,1}^{\mathrm{endo}}
\big).
\end{equation}

\textbf{Exogenous Correction Loss}
uses the following target correction:
\begin{equation}
\Delta_{L+1:L+H,1}
=
\mathbf{Y}_{L+1:L+H,1}^{\mathrm{endo}}
-
\hat{\mathbf{Y}}^{\mathrm{base}}_{L+1:L+H,1},
\end{equation}
where $\Delta_{L+1:L+H,1}\in \mathbb{R}^{1\times H}$ denotes the target correction.
Accordingly, the exogenous correction loss minimizes the discrepancy between the predicted correction $\hat{\boldsymbol{\delta}}$, defined in Eq.~\eqref{eq:delta}, and the target correction.
This supervision guides the model to learn correction signals derived from future exogenous variables and capture the effects of variations in future external conditions on the target series.
The final training objective is given by:
\begin{gather}
\mathcal{L}_{\mathrm{corr}}
=
\mathrm{MSE}
\big(
\boldsymbol{\hat{\delta}},\Delta_{L+1:L+H,1}
), \\
\mathcal{L}
=
\lambda \, \mathcal{L}_{\mathrm{base}}
+
(1 - \lambda) \, \mathcal{L}_{\mathrm{corr}},
\end{gather}
where $\lambda \in [0,1]$ controls the trade-off between endogenous univariate forecasting accuracy and exogenous correction learning.
CorrLoss preserves the stability and reliability of endogenous forecasting while enabling more precise and effective utilization of exogenous information for forecast correction.

\section{Experiments}

\subsection{Experimental Settings}

\paragraph{\textbf{Dataset}}
Table~\ref{tab:dataset_summary} summarizes the datasets used in our experiments.
To comprehensively evaluate CorrNet, we carefully select three representative forecasting tasks characterized by distinct exogenous dependency patterns, including:

\textbf{(1) Electricity Price Forecasting.}
We adopt the EPF benchmark~\cite{EPF}, which contains five regional electricity price datasets collected from different markets. The forecasting target is future electricity prices, while the exogenous variables consist of forecasted electricity load and power generation. In practice, electricity prices typically exhibit delayed responses to these exogenous variables, resulting in complex lagged dependency structures~\cite{electricity_lag1,electricity_lag2}.

\begin{table*}[t]
\centering
\caption{Full results of the forecasting task on the PV Power and Residential Load datasets. The dataset names indicate the geographic locations of photovoltaic (PV) generation devices and residential electricity load.}
\label{tab:pv_load}
\setlength{\tabcolsep}{3pt}

\resizebox{\textwidth}{!}{
\begin{tabular}{c|cc|cc|cc|cc|cc|cc|cc|cc|c}
\toprule
\multirow[c]{3}{*}{\raisebox{-0.8ex}{\textbf{Method}}}
& \multicolumn{6}{c|}{\textbf{PV}}
& \multicolumn{6}{c|}{\textbf{Load}}
& \multicolumn{2}{c|}{\textbf{AVG}}
& \multicolumn{2}{c|}{\textbf{Improvement (\%)}}
& \multicolumn{1}{c}{\textbf{Best Count}} \\
\cmidrule(lr){2-7} \cmidrule(lr){8-13} \cmidrule(lr){14-15} \cmidrule(lr){16-17} \cmidrule(lr){18-18}

& \multicolumn{2}{c|}{Wittorf}
& \multicolumn{2}{c|}{Dortmund}
& \multicolumn{2}{c|}{Apen}
& \multicolumn{2}{c|}{Wittorf}
& \multicolumn{2}{c|}{Dortmund}
& \multicolumn{2}{c|}{Apen}
& \multicolumn{2}{c|}{Overall}
& \multirow{2}{*}{MSE}
& \multirow{2}{*}{MAE}
& \multirow{2}{*}{Total}
\\

\cmidrule(lr){2-3}
\cmidrule(lr){4-5}
\cmidrule(lr){6-7}
\cmidrule(lr){8-9}
\cmidrule(lr){10-11}
\cmidrule(lr){12-13}
\cmidrule(lr){14-15}

& MSE & MAE
& MSE & MAE
& MSE & MAE
& MSE & MAE
& MSE & MAE
& MSE & MAE
& MSE & MAE
& &
 \\

\midrule
DLinear (2023) & 0.573 & 0.452 & 0.342 & 0.300 & 0.576 & 0.423 & 1.015 & 0.687 & 1.004 & 0.652 & 1.161 & 0.655 & 0.779 & 0.528 & - & - & 0 \\
w/ CorrNet & \textbf{0.504} & \textbf{0.421} & \textbf{0.286} & \textbf{0.277} & \textbf{0.535} & \textbf{0.415} & \textbf{0.990} & \textbf{0.670} & \textbf{0.974}  & \textbf{0.619} & \textbf{1.147} & \textbf{0.651} & \textbf{0.739} & \textbf{0.509} & \textbf{5.1\%} & \textbf{3.6\%} & \textbf{14} \\
\midrule

PatchTST (2023) & 0.554 & 0.450 & 0.359 & 0.324 & 0.715 & 0.473 & 1.079 & 0.717 & 1.004 & 0.600 & \textbf{1.163} & 0.652 & 0.812 & 0.536 & - & - & 1 \\
w/ CorrNet & \textbf{0.535} & \textbf{0.439} & \textbf{0.335} & \textbf{0.307} & \textbf{0.640} & \textbf{0.452} & \textbf{1.020} & \textbf{0.689} & \textbf{0.986} & \textbf{0.598} & 1.165 & \textbf{0.651} & \textbf{0.780} & \textbf{0.523} & \textbf{4.0\%} & \textbf{2.5\%} & \textbf{13} \\
\midrule

Crossformer (2023) & 0.510 & 0.433 & 0.311 & \textbf{0.284} & 0.617 & 0.449 & 1.121 & 0.698 & 0.971 & 0.604 & 1.150 & 0.699 & 0.780 & 0.528 & - & - & 1 \\
w/ Future-Exog. & \textbf{0.385} & \textbf{0.377} & 0.331 & 0.290 & 0.527 & \textbf{0.399} & 1.213 & 0.716 & 1.031 & 0.612 & 1.195 & \textbf{0.635} & 0.780 & 0.505 & 0.0\% & 4.4\% & 4 \\
w/ CorrNet & 0.453 & 0.402 & \textbf{0.299} & 0.289 & \textbf{0.516} & 0.402 & \textbf{0.994} & \textbf{0.668} & \textbf{0.956} & \textbf{0.558} & \textbf{1.138} & 0.640 & \textbf{0.726} & \textbf{0.493} & \textbf{6.9\%} & \textbf{6.6\%} & \textbf{9} \\
\midrule

iTransformer (2024) & 0.525 & 0.425 & 0.330 & 0.298 & 0.562 & 0.419 & 1.065 & 0.703 & 1.013 & 0.605 & 1.185 & 0.663 & 0.780 & 0.519 & - & - & 0 \\
w/ Future-Exog. & 0.520 & 0.418 & 0.351 & 0.309 & \textbf{0.509} & \textbf{0.417} & 1.060 & 0.706 & 1.016 & 0.608 & 1.172 & \textbf{0.656} & 0.771 & 0.519 & 1.1\% & 0.0\% & 3 \\
w/ CorrNet & \textbf{0.488} & \textbf{0.412} & \textbf{0.295} & \textbf{0.280} & 0.553 & 0.419 & \textbf{1.021} & \textbf{0.672} & \textbf{0.997} & \textbf{0.593} & \textbf{1.164} & \textbf{0.656} & \textbf{0.753} & \textbf{0.505} & \textbf{3.5\%} & \textbf{2.6\%} & \textbf{12} \\
\midrule

TimeXer (2024) & 0.543 & 0.441 & 0.339 & 0.306 & 0.660 & 0.457 & 1.081 & 0.715 & 1.030 & 0.603 & 1.245 & 0.688 & 0.816 & 0.535 & - & - & 0 \\
w/ Future-Exog. & 0.508 & 0.427 & 0.329 & 0.306 & \textbf{0.592} & \textbf{0.442} & 1.087 & 0.723 & 1.022 & 0.591 & 1.205 & 0.665 & 0.791 & 0.526 & 3.2\% & 1.7\% & 2 \\
w/ CorrNet & \textbf{0.483} & \textbf{0.414} & \textbf{0.322} & \textbf{0.302} & 0.615 & 0.443 & \textbf{0.984} & \textbf{0.678} & \textbf{0.979} & \textbf{0.585} & \textbf{1.153} & \textbf{0.647} & \textbf{0.756} & \textbf{0.511} & \textbf{7.4\%} & \textbf{4.4\%} & \textbf{12} \\
\midrule

CrossLinear (2025) & 0.552 & 0.441 & 0.355 & 0.307 & 0.599 & 0.435 & 1.065 & 0.705 & 1.006 & 0.601 & 1.176 & \textbf{0.646} & 0.792 & 0.522 & - & - & 1 \\
w/ Future-Exog. & 0.542 & 0.437 & 0.337 & 0.300 & 0.595 & 0.427 & \textbf{1.035} & 0.700 & 1.001 & 0.602 & 1.189 & 0.667 & 0.783 & 0.522 & 1.1\% & 0.1\% & 1 \\
w/ CorrNet & \textbf{0.509} & \textbf{0.428} & \textbf{0.328} & \textbf{0.299} & \textbf{0.568} & \textbf{0.426} & 1.050 & \textbf{0.678} & \textbf{0.996} & \textbf{0.596} & \textbf{1.165} & 0.661 & \textbf{0.769} & \textbf{0.515} & \textbf{2.9\%} & \textbf{1.5\%} & \textbf{12} \\

\bottomrule
\end{tabular}
}
\end{table*}

\textbf{(2) Photovoltaic Power Forecasting.}
We collect site-level photovoltaic (PV) power generation data from three locations in Germany, namely Wittorf, Dortmund, and Apen, along with the corresponding meteorological measurements. In this task, the endogenous variable is PV power output, and the exogenous variables include Global Horizontal Irradiance (GHI), Solar Elevation Angle (Elev Ang), Estimated Solar Radiation (Solar Rad), Diffuse Horizontal Irradiance (DHI), and Direct Normal Irradiance (DNI). Photovoltaic power generation is strongly influenced by meteorological conditions\cite{PV_weather_influence1,PV_weather_influence2}, exhibiting near-synchronous dependencies between exogenous inputs and the prediction target~\cite{PV_instantaneous}.

\textbf{(3) Residential Load Forecasting.}
We obtain household-level electricity load data corresponding to the same sites in Task (2), forming three residential load datasets.
The exogenous variables include temperature and relative humidity, which significantly influence electricity load and are widely used in load forecasting models due to their complex effects on consumption patterns~\cite{Load1,Load2}.

These three tasks cover a broad spectrum of exogenous influence mechanisms, enabling a comprehensive evaluation of model performance under diverse dependency structures.

\paragraph{\textbf{Baselines}}

We include six representative time series forecasting models as baselines. These models cover diverse variable dependency modeling paradigms, including: 1) Channel-independent methods: DLinear ~\cite{Dlinear} and PatchTST ~\cite{PatchTST},
2) Multivariate methods: iTransformer ~\cite{itransformer} and Crossformer ~\cite{crossformer}, and
3) Exogenous-based methods: TimeXer ~\cite{timexer} and CrossLinear ~\cite{crosslinear}.
To evaluate the generality of the proposed CorrNet, all baseline models are integrated with CorrNet in a plug-and-play manner and compared against their original performance. In addition, to ensure a fair comparison, we construct baseline variants that incorporate future exogenous sequences (w/ Future-Exog.). This design also enables a systematic investigation of the impact of future exogenous information on different models, as reported in Table~\ref{tab:main_results_epf}.

\paragraph{\textbf{Implementation Details}}

For the EPF dataset, the experimental settings follow those of TimeXer \cite{timexer}, with the lookback window $T$ fixed to 168 and the forecasting horizon $H$ set to 24. For the PV Power and Residential Load datasets, both the lookback window and the forecasting horizon are set to 96.
All models are implemented in Python 3.8 using PyTorch 2.4.1 and trained with the Adam optimizer~\cite{adam}. Model performance is evaluated using MSE (Mean Squared Error) and MAE (Mean Absolute Error). The implementation is developed based on the repository provided by IF \cite{implicit_decode}. All experiments are conducted on a machine equipped with a 32-core AMD EPYC 7542 CPU and eight NVIDIA RTX 3090 GPUs.

\subsection{Main Results}

\begin{table}[!t]
\centering
\caption{Ablation study of CorrNet. This table reports the effects of ablating the gating mechanism in the corrective network (w/o Gate), the Attentional Variate Aggregator (w/o AVA), and the Correction-based Loss (w/o CorrLoss).}
\label{ablation}
\footnotesize
\setlength{\tabcolsep}{2pt}
\renewcommand{\arraystretch}{1.08}
\begin{tabularx}{\linewidth}{@{}>{\centering\arraybackslash}X|*{2}{>{\centering\arraybackslash}X}|*{2}{>{\centering\arraybackslash}X}|*{2}{>{\centering\arraybackslash}X}|*{2}{>{\centering\arraybackslash}X}@{}}
\toprule
Dataset
& \multicolumn{2}{c|}{CorrNet}
& \multicolumn{2}{c|}{w/o Gate}
& \multicolumn{2}{c|}{w/o AVA}
& \multicolumn{2}{c}{w/o CorrLoss} \\
\cmidrule(lr){1-1} \cmidrule(lr){2-3} \cmidrule(lr){4-5} \cmidrule(lr){6-7} \cmidrule{8-9}
Metric & MSE & MAE & MSE & MAE & MSE & MAE & MSE & MAE \\
\midrule

DE  & \textbf{0.351} & \textbf{0.370} & 0.440 & 0.419 & 0.360 & 0.375 & 0.365 & 0.377 \\
NP  & \textbf{0.214} & 0.251 & 0.251 & 0.271 & 0.223 & 0.254 & 0.215 & \textbf{0.245} \\
BE  & \textbf{0.374} & \textbf{0.241} & 0.390 & 0.246 & 0.377 & \textbf{0.241} & 0.397 & 0.250 \\
FR  & \textbf{0.386} & \textbf{0.196} & 0.406 & 0.209 & 0.396 & 0.215 & 0.410 & 0.212 \\
PJM & \textbf{0.083} & 0.187 & 0.101 & 0.199 & 0.092 & 0.190 & \textbf{0.083} & \textbf{0.186} \\
\midrule
AVG & \textbf{0.282} & \textbf{0.249} & 0.318 & 0.269 & 0.290 & 0.255 & 0.294 & 0.254 \\
\bottomrule
\end{tabularx}
\end{table}

Table~\ref{tab:main_results_epf} and Table~\ref{tab:pv_load} present the experimental results on forecasting tasks with exogenous variables for baseline models, their variants augmented with future exogenous inputs (w/ Future-Exog.), and CorrNet equipped with the corresponding baseline models. CorrNet generally outperforms both baseline models and their exogenous-augmented variants (w/ Future-Exog.) across the MSE and MAE metrics, achieving performance gains of up to 21.0\%, thereby demonstrating its effectiveness and robustness in many-to-one forecasting scenarios.

Compared with the original baselines, the variants with access to future exogenous sequences (w/ Future-Exog.) generally achieve improved performance, indicating that the prior information contained in future exogenous series provides greater benefits for forecasting than the detrimental effects introduced by noise and uncertainty.
Building upon this observation, CorrNet further exploits future exogenous information through its output-level correction strategy. Its superior performance over the w/ Future-Exog. variants suggests that explicitly learning corrections to endogenous base predictions facilitates the effective utilization of incremental predictive information provided by future exogenous variables. Moreover, the gated corrective mechanism and Attentional Variate Aggregator filter and adaptively combine exogenous signals, enabling more precise and stable correction learning.

In addition, CorrNet achieves larger relative reductions in MSE than in MAE, suggesting that the proposed correction framework is particularly effective at reducing large forecasting errors.

\begin{figure}[!t]
  \centering
  \includegraphics[width=\linewidth]{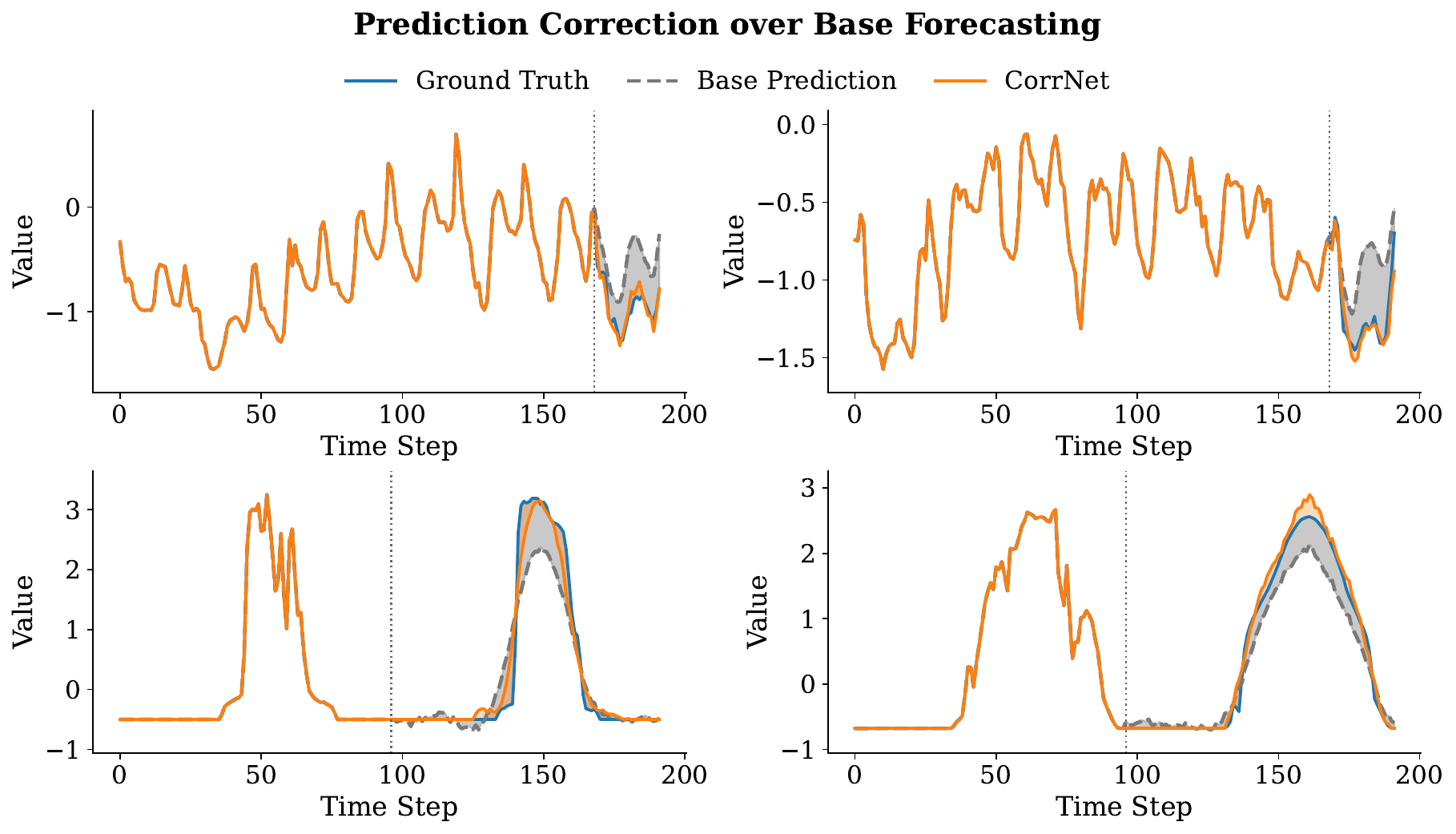}
  \caption{Forecasting performance of CorrNet (orange) and the uncorrected base prediction (gray) in comparison with the ground truth (blue). The shaded gray region highlights the performance improvement achieved by our corrective framework.}
    \label{correction_case}
  \Description{gate}
\end{figure}

\subsection{Ablation Study}

To evaluate the effectiveness of each component in CorrNet, we conduct ablation studies on the EPF benchmark~\cite{EPF}, following the experimental protocol of TimeXer~\cite{timexer}.

As shown in Table~\ref{ablation}, removing the gating mechanism (w/o Gate) causes the largest performance degradation, highlighting its critical role in CorrNet. Without gating, noisy or weakly relevant exogenous signals may interfere with correction learning, leading to less accurate forecasts.
Moreover, the inferior performance of w/o AVA and w/o CorrLoss further underscores the importance of the Attentional Variate Aggregator and the Correction-based Loss. Without AVA, the model fails to effectively distinguish the relative importance of different exogenous variables, while removing CorrLoss weakens the supervision of correction signals, leading to inaccurate correction learning and consequent performance degradation.

\begin{figure}[!t]
  \centering
  \includegraphics[width=\linewidth]{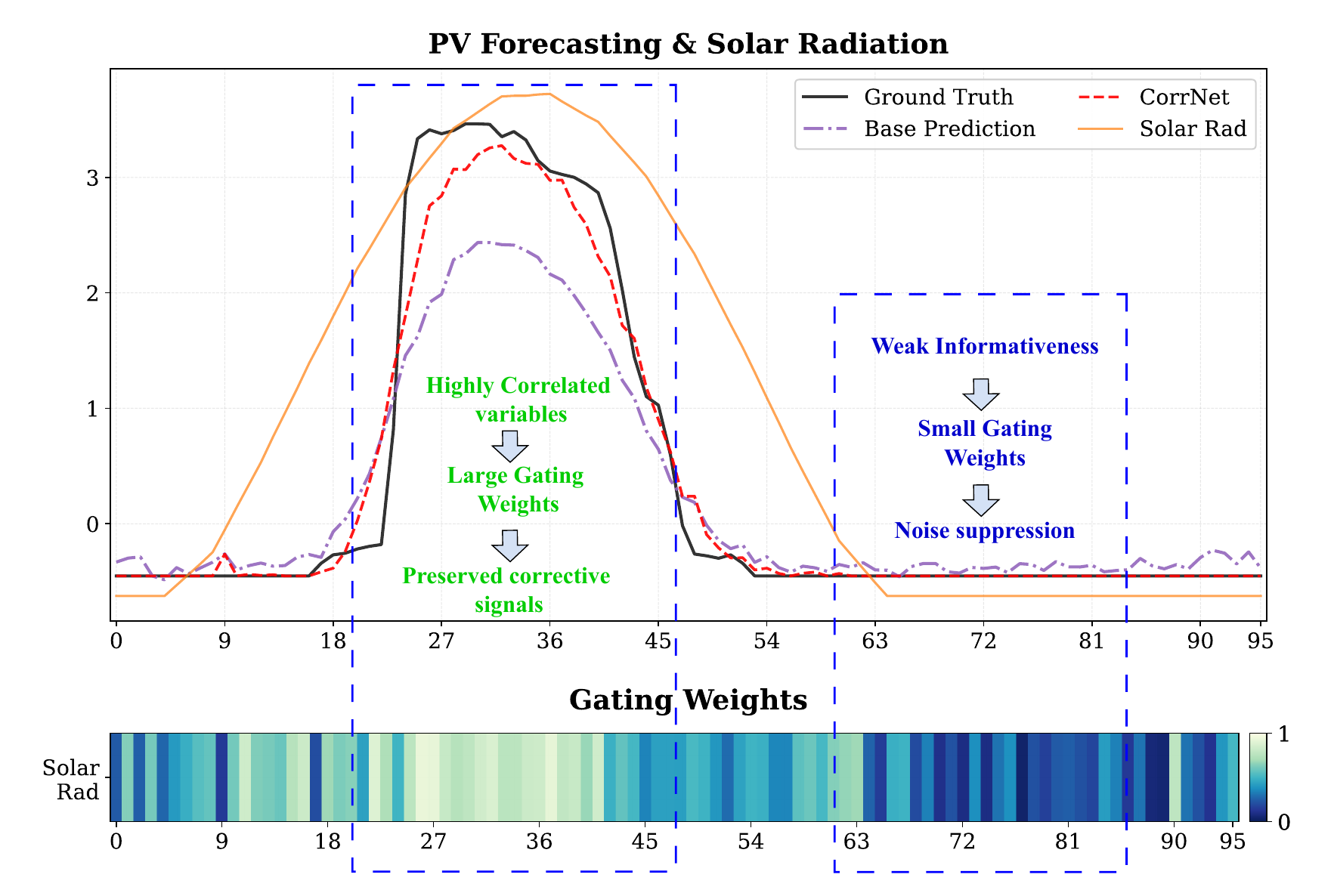}
  \caption{Visualization of PV forecasting and adaptive gating behavior. The upper panel compares ground truth, base forecast, and CorrNet output, together with solar radiation, while the lower panel shows the learned gating weights. CorrNet assigns larger gating weights to highly correlated regions to preserve corrective signals and suppresses noise via smaller weights in weakly informative intervals.}
    \label{gate}
  \Description{gate}
\end{figure}

\begin{figure*}[!t]
  \centering
  \includegraphics[width=.86\textwidth]{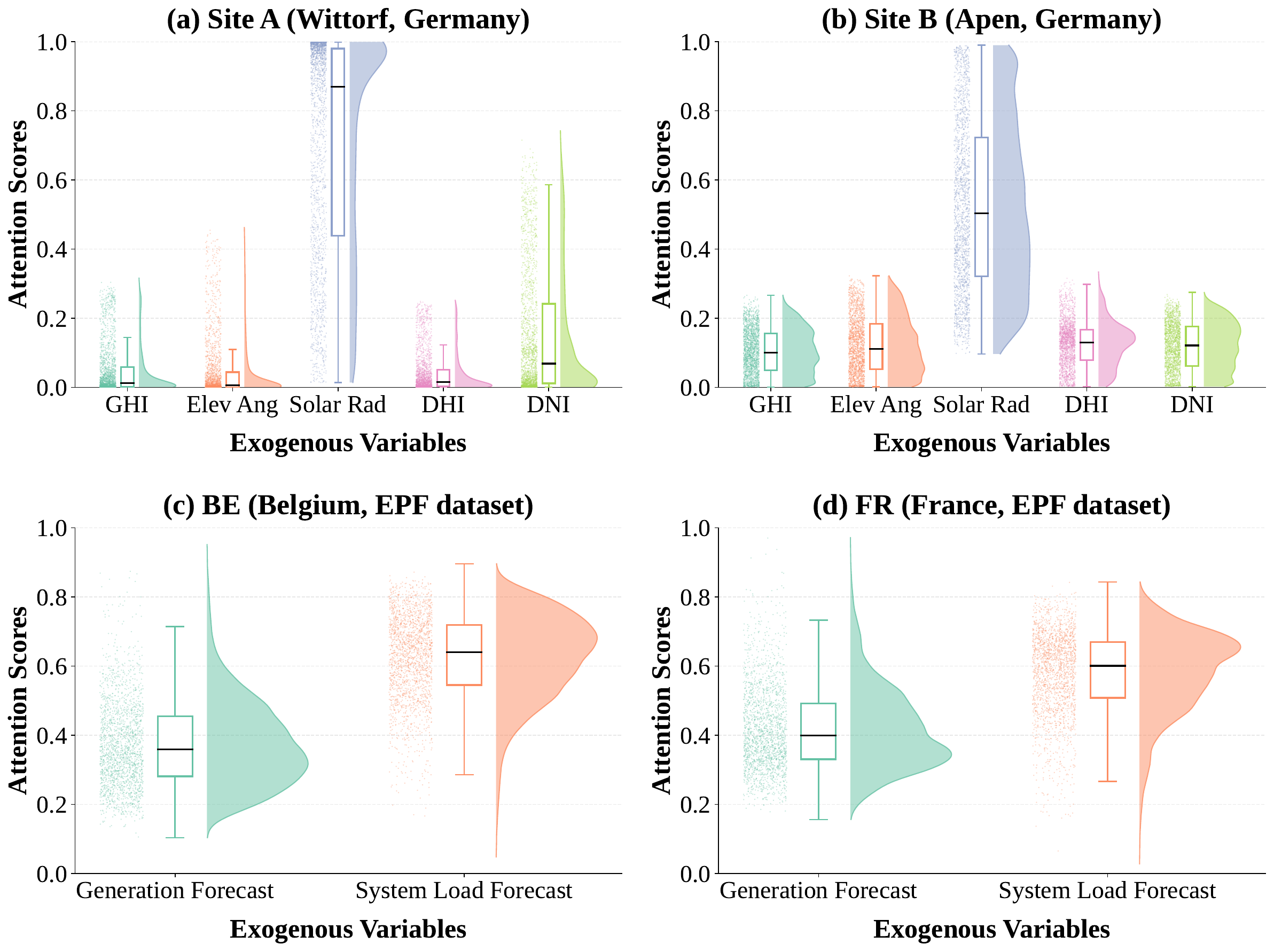}
  \caption{Violin plots of attention score distributions over exogenous variables on the PV and EPF datasets. The results illustrate the relative importance learned by the Attentional Variate Aggregator across different PV sites and electricity markets.}
  \label{fig:router}
\end{figure*}

\subsection{Effectiveness}

\paragraph{\textbf{Forecast Correction}}

CorrNet learns corrective signals from future exogenous sequences to refine the base forecast generated by a TSF model using historical endogenous inputs. This design explicitly models how future external conditions dynamically perturb the evolution of the target series.

As shown in Figure~\ref{correction_case}, base forecasts suffer from pronounced deviations, especially around turning points and high-variance regions. In contrast, CorrNet produces substantially more accurate trajectories by applying learned corrective signals. During the prediction horizon, environmental changes introduce perturbations to the endogenous sequence, and CorrNet effectively captures these perturbations through exogenous-driven correction learning. As a result, CorrNet achieves superior adaptability to dynamic environments and yields more precise predictions.

\paragraph{\textbf{Adaptive Filtering via Gating}}
\label{eff:gate}

During the generation of correction signals, the gating mechanism dynamically modulates the magnitude of exogenous-driven corrections, enabling CorrNet to adaptively regulate the influence of future external information.
As illustrated in Figure~\ref{gate}, when the exogenous variable exhibits strong correlation with the target series, the gating network assigns large weights, preserving informative corrective signals and substantially improving the forecasting accuracy. In contrast, in regions where the exogenous signal is weakly informative or noisy, the gating mechanism produces small weights, effectively suppressing unreliable corrections.
This adaptive filtering strategy enables CorrNet to selectively exploit informative external cues while mitigating the adverse effects of noise and uncertainty, thereby yielding more stable forecasting performance and stronger generalization capability.

\paragraph{\textbf{Interpretability of the AVA}}

CorrNet employs the Attentional Variate Aggregator (AVA) to aggregate correction signals from different exogenous variables. Among them, Solar Radiation directly estimates actual irradiance, while Elevation Angle exhibits strong periodicity. Meanwhile, GHI, DHI, and DNI are clear-sky radiation indicators whose reliability is more affected by weather and cloud coverage. As shown in Figure~\ref{fig:router}(a) and (b) for PV forecasting, CorrNet assigns the highest attention weight to Solar Radiation, indicating that AVA can effectively identify the most influential variable for PV forecasting.

Figures~\ref{fig:router}(c) and (d) present results on electricity price forecasting in Belgium and France, where higher weights are consistently assigned to system load. This behavior aligns well with the characteristics of real-world markets: France’s high share of nuclear generation~\cite{nuclear_energy,france_1,france_2} leads to a stable supply of electricity, making prices more sensitive to demand-side variations, i.e. system load. Moreover, the strong coupling between the Belgian and French markets~\cite{EPF} results in similar weighting patterns on the BE dataset. Overall, the variable weighting learned by the AVA is thus consistent with empirical evidence, validating the effectiveness of the proposed module.

\begin{figure}[t]
  \centering
  \includegraphics[width=\linewidth]{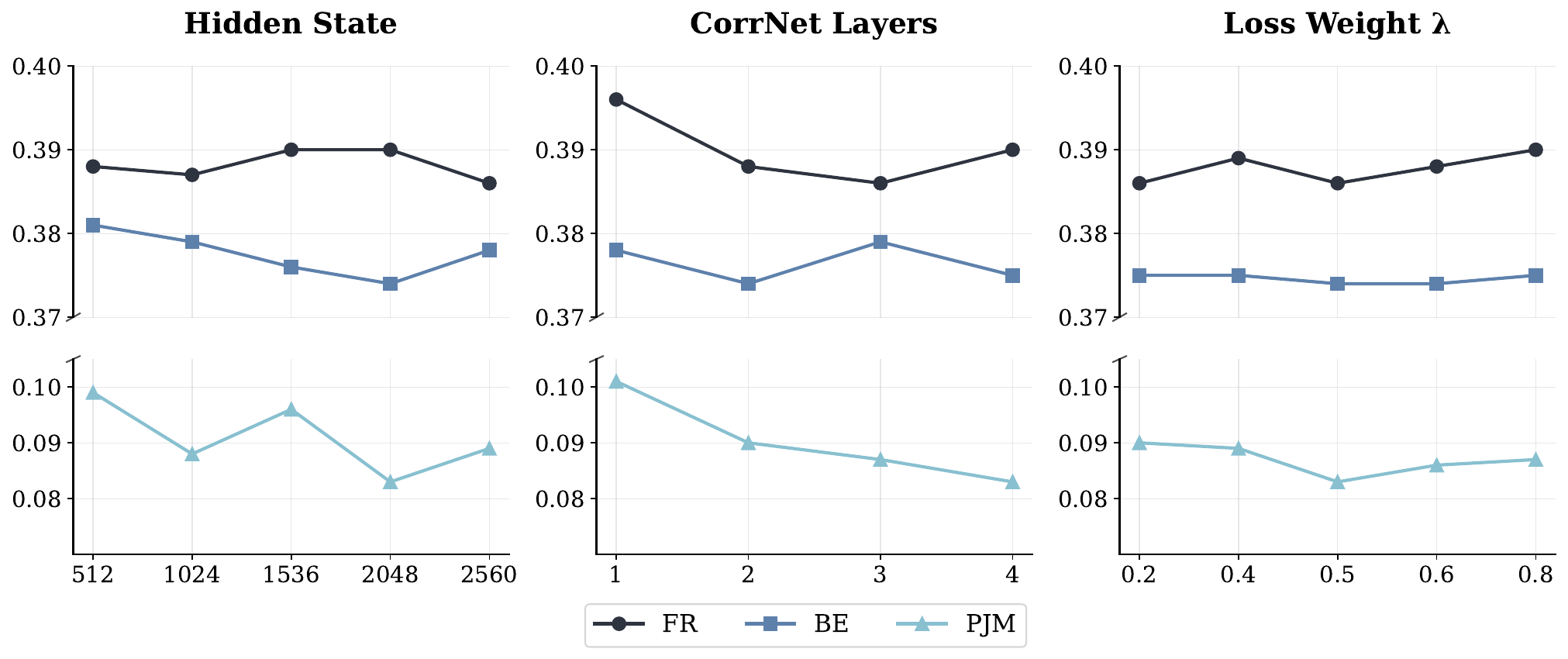}
  \caption{Sensitivity analysis of hyperparameters, including the hidden state dimension, the number of layers in the Gated Corrective Network, and the loss weight \(\lambda\).}
  \label{hyperparameter}
  \Description{gate}
\end{figure}

\paragraph{\textbf{Hyperparameter Analysis}}

CorrNet includes three primary hyperparameters: the number of linear layers and the hidden dimension of the Gated Corrective Network, as well as the loss weight $\lambda$. To examine hyperparameter sensitivity, we conduct a series of experiments on the FR, BE, and PJM datasets from EPF.
As shown in Figure~\ref{hyperparameter}, CorrNet exhibits stable performance across a wide range of hyperparameter settings, indicating low sensitivity to hyperparameter choices. In particular, varying the hidden dimension, network depth, and loss weight $\lambda$ leads to only marginal performance fluctuations, demonstrating the robustness of the proposed architecture and the effectiveness of the CorrLoss. Overall, these results confirm the stability and reliability of CorrNet under diverse hyperparameter configurations in exogenous forecasting scenarios.

\subsection{Computational Complexity}

Let $N$ denote the number of exogenous variables and $T$ the historical lookback length. For a fixed forecasting horizon $H$, hidden width, and network depth, the additional computational complexity of the correction branch is $\mathcal{O}(N)$. The shared corrective MLP and gating mechanism process each exogenous series independently, while AVA computes variable-level weights and aggregates the resulting corrections without constructing an $N\times N$ interaction matrix. In comparison, full variable-wise self-attention introduces a quadratic $\mathcal{O}(N^2)$ interaction term~\cite{itransformer}. The correction branch operates on future exogenous sequences and the base forecast, so its computational cost is independent of $T$. The overall cost is therefore the cost of the base predictor plus this linear-in-$N$ correction overhead.

\subsection{Robustness to Noisy Exogenous Inputs}

In real-world applications, future exogenous variables are typically obtained through prediction systems. These systems are subject to noise and occasional failure, consequently introducing noise and low-quality exogenous data. As illustrated in Fig.~\ref{gate}, CorrNet utilizes a gating mechanism to filter noise and extract useful information. To further investigate CorrNet's ability to handle low-quality data, we replace the original exogenous variable values with random and zero values at ratios ranging from 5\% to 95\%, then input them into CorrNet for forecasting on the FR and PJM datasets.

\begin{figure*}[t]
  \centering
  \includegraphics[width=\textwidth]{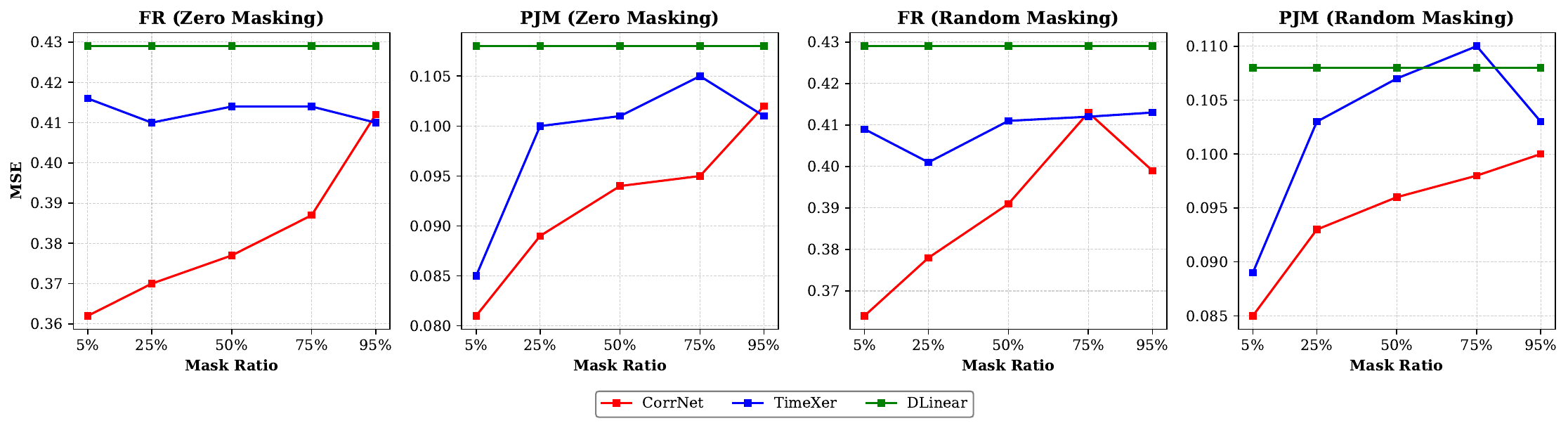}
  \caption{Forecasting performance on the FR and PJM datasets under different masking strategies for exogenous series, including random masking and zero masking.}
  \label{app:missing_values}
\end{figure*}

As shown in Figure~\ref{app:missing_values}, CorrNet outperforms TimeXer across most mask ratios, indicating its superior ability to adapt to low-quality data. DLinear, being channel-independent and serving as a baseline without exogenous variables, performs worse than CorrNet when 95\% of the exogenous inputs are masked, highlighting CorrNet's ability to capture valuable information even under severe corruption of exogenous inputs. Therefore, CorrNet demonstrates strong adaptability in scenarios with noisy exogenous variables, a common challenge when using future exogenous information.

\subsection{Sensitivity to Lookback Window Length and Forecast Horizon}

\begin{figure}[t]
  \centering
  \includegraphics[width=\linewidth]{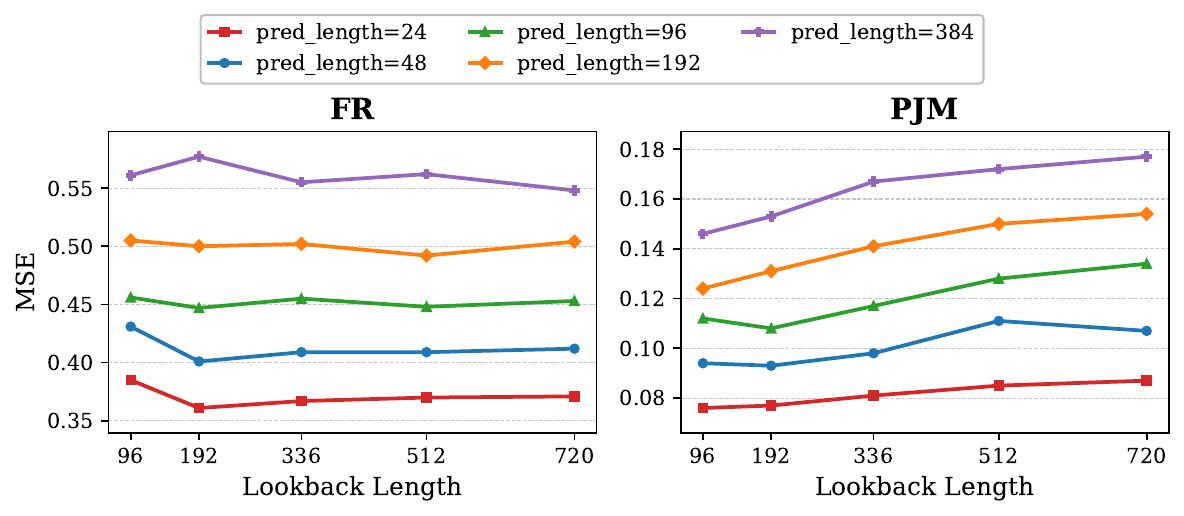}
  \caption{Forecasting performance on the FR and PJM datasets under different lookback lengths for endogenous series.}
  \label{app:lookback_window}
\end{figure}

As shown in Figure~\ref{app:lookback_window}, we present the performance of CorrNet with varying lookback window lengths and prediction horizons. On the FR dataset, CorrNet demonstrates stable performance across different lookback lengths. On the PJM dataset, performance degrades slightly when both the prediction length and lookback length are large. Our results indicate that increasing the lookback length does not necessarily lead to improved forecasting accuracy, which is consistent with findings from other studies~\cite{lookback1,lookback2}. Because temporal dependency patterns differ across datasets, model performance often responds differently to changes in the lookback window length and prediction horizon. In particular, for the PJM dataset, the forecast accuracy may be more influenced by short-term patterns rather than long-term history.

\FloatBarrier
\section{Conclusion}

In this paper, we propose CorrNet, a plug-and-play corrective framework for time series forecasting with future exogenous variables. CorrNet has three key contributions:
1) the Gated Corrective Network learns corrective signals from future exogenous sequences and adaptively filters noisy or weakly relevant information;
2) the Attentional Variate Aggregator adaptively combines variable-specific corrections to capture heterogeneous exogenous influences; and
3) the Correction-based Loss jointly supervises endogenous forecasting and exogenous correction, facilitating stable and accurate correction learning.
Extensive experiments on 11 real-world datasets spanning three domains demonstrate that CorrNet consistently outperforms existing methods, achieving improved accuracy, robustness, and generalization through the selective integration of future exogenous information into endogenous forecasts.


\end{document}